\documentclass[runningheads]{llncs}
\usepackage[T1]{fontenc}
\usepackage{newtxtext}
\usepackage[varvw]{newtxmath}
\usepackage{graphicx}
\usepackage{amsmath}
\usepackage{booktabs}
\usepackage{xcolor}
\usepackage{tikz}
\usetikzlibrary{arrows.meta,fit,backgrounds}
\usepackage[hidelinks]{hyperref}

\newcommand{\R}{\mathbb{R}}
\newcommand{\E}{\mathbb{E}}
\newcommand{\G}{\mathbf{G}}
\newcommand{\sg}{\operatorname{sg}}
\newcommand{\Enc}{\mathcal{E}}
\newcommand{\Dec}{\mathcal{D}}
\newcommand{\A}{\mathcal{A}}
\newcommand{\pool}{\operatorname{Pool}_{\G}}

\begin{document}

\title{MedDriftWM: One-Step Medical World Models\\via Multi-Positive Drifting for Treatment Planning}
\titlerunning{MedDriftWM: One-Step Medical World Models via Drifting}

\author{Md Rifat Ur Rahman\inst{1} \and Md Abtahi Majeed Chowdhury\inst{2}}
\authorrunning{M. R. U. Rahman and M. A. M. Chowdhury}
\institute{BUET \email{1806033@eee.buet.ac.bd} \and BUET \email{1024052029@cse.buet.ac.bd}}

\maketitle

\begin{abstract}
Choosing a cancer treatment means comparing how a tumor would evolve under each option, yet a retrospective cohort records only one treatment and one follow-up scan per patient.
Medical world models address this by generating follow-up images conditioned on a treatment and scoring them for outcome, but current models rely on multi-step diffusion, so each simulated follow-up costs tens to hundreds of network evaluations and limits how many treatments and samples a planner can afford.
We present MedDriftWM, an action-conditioned 3D medical world model trained with generative modeling via drifting, which produces a follow-up scan in a single forward pass.
Drifting estimates its training field from many data samples per condition, but in a world model each condition (history and treatment) is observed once, so prior drifting world models use a single positive. We show that this gives sample spread that carries no information about the true response spread, which makes risk-aware planning ill-posed.
We therefore construct positives for conditions observed once by borrowing, for the tumor-change feature of each sample, the responses of comparable patients who received the same treatment, weighted by a kernel on their histories; its equilibrium is a Nadaraya--Watson estimate of the conditional response law, with an explicit bias--variance trade-off.
We further characterize the bias that null-sample accentuation introduces at the correct answer, and give a planning regret bound in which one-step generation shrinks the Monte Carlo term by $\sqrt{T}$ at equal compute, where $T$ is the number of diffusion steps.
On HCC-TACE-Seg and MU-Glioma-Post, MedDriftWM gives the lowest tumor error at the cost of a deterministic network (15--47$\times$ faster than a latent diffusion model), the most stable multi-visit rollouts, the best energy score of the response distribution, and the expected lipiodol difference between TACE regimens; on a semi-synthetic benchmark with known counterfactuals, it has the lowest counterfactual error and planning regret.
\end{abstract}

\section{Introduction}

Treatment planning is a counterfactual question.
For a patient with hepatocellular carcinoma (HCC) who is a candidate for transarterial chemoembolization (TACE), or a patient with glioma under follow-up, the clinician would like to compare how the tumor and the patient's survival would evolve under each available regimen.
Longitudinal imaging makes part of this question observable, but each patient contributes a single treated trajectory: the alternative futures are never seen.

Medical world models~\cite{yang2025mewm,gao2026camewm,ding2025clarity} approach the problem generatively.
A dynamics model synthesizes the follow-up scan that a given treatment would produce, and an outcome model scores the synthetic scan, so candidate treatments can be ranked by their simulated outcomes.
MeWM~\cite{yang2025mewm} established this loop for TACE with a 3D tumor diffusion model and survival-based inverse dynamics; CaMeWM~\cite{gao2026camewm} restricted it to regimens with empirical support and evaluated the resulting policy with cross-fitted doubly robust estimators; CLARITY~\cite{ding2025clarity} moved the dynamics into a structured latent space with patient context.
These dynamics models are either diffusion models, whose sampling takes tens to hundreds of network evaluations per follow-up, or deterministic predictors, which return a single future.

Both choices are poorly matched to planning.
A planner must evaluate every candidate treatment (and, for multi-visit protocols, every sequence of treatments) with enough samples to estimate the expected outcome and its spread.
With iterative sampling this cost grows linearly in the number of sampling steps, and with a deterministic predictor the spread is not available at all.
In robotics, DriftWorld~\cite{lu2026driftworld} removed the sampling cost by training an action-conditioned world model with generative modeling via drifting~\cite{deng2026drifting}, which moves the generated distribution towards the data during training so that inference takes one forward pass.
Transferring this idea to medicine raises a problem that robot video does not: medical cohorts are small, each condition (patient history and treatment) is observed exactly once, and the quantity a planner needs is the \emph{distribution} of treatment response, not one plausible image.

Drifting models and their Wasserstein-gradient-flow variants~\cite{deng2026drifting,han2026wflow,jeon2026uwflow,nurgulan2026rwflow} estimate the field from a batch of many data samples for each condition, such as 64 images per class on ImageNet. In a world model each condition has exactly one recorded future, so DriftWorld uses a single positive. We show that this single-positive objective cannot learn the response distribution: with one positive per condition, the attraction term is a plain regression pull, and the spread of generated samples is fixed by the kernel, the temperature and the number of samples rather than by the data (Proposition~\ref{prop:single}).
A risk-aware planner that penalizes the spread of simulated outcomes is then penalizing a hyperparameter.
We address this with a response view in which each sample's tumor-change feature is attracted to the responses of comparable patients who received the same treatment, weighted by a kernel on their histories.

\noindent\textbf{Contributions.}
\begin{enumerate}
\item We introduce MedDriftWM, to our knowledge the first medical world model trained by drifting: a gated, action-conditioned 3D latent generator that simulates a follow-up scan in one forward pass and supports multi-visit rollouts with self-forcing.
\item Each condition in a world model is observed once, so drifting has a single positive. We construct \emph{neighbor-borrowed positives}: the responses of comparable patients who received the same treatment, weighted by a kernel on their histories. We prove that the resulting target is a Nadaraya--Watson estimate of the conditional response distribution, with a bias bounded in Wasserstein distance by the history kernel width and a variance controlled by the effective number of neighbors (Propositions~\ref{prop:single}--\ref{prop:biasvar}); the single-positive objective is recovered at zero kernel width.
\item We derive the bias that null-sample accentuation~\cite{lu2026driftworld} leaves at the correct answer and show that it is largest for small but real changes (Proposition~\ref{prop:acc}), a regime that is common after treatment.
\item We bound the regret of the resulting planner and show that, at a fixed compute budget, one-step generation reduces its Monte Carlo term by a factor $\sqrt{T}$ relative to a $T$-step diffusion model (Theorem~\ref{thm:regret}).
\item We evaluate on HCC-TACE-Seg (CT, TACE regimens) and MU-Glioma-Post (multi-visit MRI) against persistence, a deterministic U-Net, a latent diffusion model and the single-positive drifting model, and on a semi-synthetic benchmark with known counterfactuals.
\end{enumerate}

\section{Related Work}

\noindent\textbf{Medical world models and tumor evolution.}
Predicting future disease states from imaging has been studied as tumor growth modeling~\cite{petersen2019glioma} and, more recently, as treatment-conditioned generation.
MeWM~\cite{yang2025mewm} couples a vision--language policy, a 3D diffusion tumor generator and survival-based inverse dynamics, and trains the generator with a contrastive constraint that pulls an anchor towards another patient given the same treatment.
CaMeWM~\cite{gao2026camewm} makes the causal target explicit: it admits a regimen only when comparable patients received it, generates lesion-local follow-ups with a response descriptor, a deterministic anchor and a residual diffusion model, and reports a factual-only cross-fitted AIPW policy value.
CLARITY~\cite{ding2025clarity} models context-aware trajectories in latent space for glioma and links them to survival feedback.
All three generate follow-ups with iterative samplers or deterministic regressors.
MedDriftWM keeps the generator-plus-outcome-model loop but replaces the sampler with a one-step drifting generator, and targets the conditional response distribution explicitly rather than a single plausible image.

\noindent\textbf{Fast and one-step generative models.}
Diffusion models~\cite{ho2020ddpm,rombach2022ldm} need many sampling steps; distillation~\cite{salimans2022progressive}, consistency models~\cite{song2023consistency}, rectified flow~\cite{liu2022rectified} and learned interpolant schedulers~\cite{shovon2026isplineflow} reduce this cost but usually depend on a pretrained multi-step teacher.
Generative modeling via drifting~\cite{deng2026drifting} instead trains a one-step generator from scratch with a kernel attraction--repulsion field (Sec.~\ref{sec:prelim}).
Follow-up work interprets the field as a Wasserstein gradient flow or a score difference of kernel-smoothed distributions~\cite{cao2026gfdrifting,turan2026score,lai2026unified,gretton2026wgf}, and derives new fields from Sinkhorn divergences: W-Flow~\cite{han2026wflow}, its unbalanced variant UW-Flow~\cite{jeon2026uwflow}, and RW-Flow on compact manifolds~\cite{nurgulan2026rwflow}.
All of these estimate the field from many target samples per condition.
DriftWorld~\cite{lu2026driftworld} adapted drifting to action-conditioned video prediction for robots, with one positive per condition, null-sample accentuation, feature-space fields with motion weighting, and self-forcing~\cite{huang2025selfforcing}.
We build on this design and analyze where its single-positive and accentuation choices fail for small, single-observation medical cohorts.

\noindent\textbf{Counterfactual outcome estimation.}
Treatment-effect estimation from observational data requires exchangeability and positivity~\cite{hernan2020causal}; representation-based~\cite{shalit2017ite} and sequential~\cite{lim2018rmsn,bica2020crn} methods estimate effects on scalar outcomes.
Our neighbor-borrowed target borrows strength across patients with the same treatment in the spirit of kernel regression~\cite{nadaraya1964,watson1964}, but applies it to a distribution over image-derived responses, and our policy evaluation follows the inverse-propensity and doubly robust estimators used in CaMeWM~\cite{gao2026camewm}.

\section{Preliminaries}\label{sec:prelim}

\subsection{Generative Modeling via Drifting}\label{sec:drift}

A generator $f_\theta$ maps noise $\epsilon\sim p_\epsilon$ to a sample, and its pushforward $q=(f_\theta)_\#p_\epsilon$ should match the data law $p$.
Diffusion and flow models realize this pushforward iteratively at inference time; drifting models~\cite{deng2026drifting} instead move it during training.
For a kernel $\kappa$, the drift field is
\begin{equation}\label{eq:field}
V_{p,q}(x)=V^+_p(x)-V^-_q(x),\qquad
V^{\pm}(x)=\frac{\E_{y}\big[\kappa(x,y)\,(y-x)\big]}{\E_{y}\big[\kappa(x,y)\big]},
\end{equation}
with $y\sim p$ (positives) for $V^+$ and $y\sim q$ (negatives) for $V^-$: a mean shift towards the data minus a mean shift towards the generated samples.
Since $V_{p,q}=-V_{q,p}$, the field vanishes when $q=p$; when the converse holds depends on the kernel~\cite{turan2026score,nurgulan2026rwflow}.
The generator is trained with the fixed-point loss
\begin{equation}\label{eq:loss}
\mathcal L(\theta)=\E_\epsilon\big\|u-\sg\big(u+V_{p,q}(u)\big)\big\|^2,\qquad u=f_\theta(\epsilon),
\end{equation}
where $\sg$ stops the gradient. Its gradient is $-2\,\E_\epsilon[V(u)^\top\partial_\theta u]$, so each optimization step moves every sample along the field, and inference is a single forward pass.

In practice both expectations in~\eqref{eq:field} are estimated from a minibatch: $N$ generated samples, which also serve as each other's negatives, and $P$ positives drawn from the data.
For class-conditional ImageNet, each class label gets $P=64$ real images per step~\cite{deng2026drifting}.
Later work interprets the field as a Wasserstein gradient flow or a difference of scores of kernel-smoothed distributions~\cite{cao2026gfdrifting,turan2026score,lai2026unified,gretton2026wgf}.
W-Flow~\cite{han2026wflow} replaces the kernel mean shifts by Sinkhorn barycentric projections, $V(x)=T_{q,p}(x)-T_{q,q'}(x)$, UW-Flow~\cite{jeon2026uwflow} uses an unbalanced Sinkhorn divergence that is less sensitive to finite batches, and RW-Flow~\cite{nurgulan2026rwflow} extends the construction to compact manifolds.
All of these estimate the field from a batch of target samples that share one condition.

\subsection{Drifting World Models}

An action-conditioned world model generates the next observation given a history and an action, so the condition $c$ is the pair (history, action), and $p=p(\cdot\mid c)$.
DriftWorld~\cite{lu2026driftworld} trains such a model by drifting.
Because a recorded trajectory contains a single future for each condition, it uses that future as the only positive $y^+$, and $N$ generated samples for the same condition as negatives.
It computes the field on features of a frozen encoder, separately at each spatial location, with larger weights at locations that move; it adds a \emph{no-action} sample (the current frame) to the negatives to strengthen action following; and it fine-tunes on its own rollouts (self-forcing~\cite{huang2025selfforcing}).
\cite{chowdhury2026msa} show that this no-action term keeps pushing predictions even at the recorded future and correct it with semi-unbalanced optimal transport.
Section~\ref{sec:method} revisits the single positive and the no-action sample for medical cohorts.

\section{Method}\label{sec:method}

\begin{figure}[t]
\centering
\resizebox{\textwidth}{!}{%
\begin{tikzpicture}[
  font=\scriptsize, >={Stealth[length=4pt]},
  box/.style={draw, rounded corners=2pt, align=center, minimum height=7mm, inner sep=2.5pt},
  frozen/.style={box, fill=gray!15, dashed},
  train/.style={box, fill=blue!10},
  data/.style={box, draw=gray!70},
  view/.style={box, fill=orange!15, text width=#1, minimum height=19mm},
  plan/.style={box, fill=green!12, text width=24mm, minimum height=19mm},
  op/.style={draw, circle, inner sep=0.6pt, font=\footnotesize},
  lab/.style={font=\scriptsize\itshape, text=gray!60!black},
]
\node[data]   (x)    at (0,0)    {$X_0,\ X_t$};
\node[frozen] (enc)  at (1.8,0)  {Encoder $\Enc$};
\node[data]   (z)    at (3.5,0)  {$z_0,\ z_t$};
\node[train, minimum width=19mm, minimum height=11mm] (unet) at (5.9,0) {3D U-Net $f_\theta$};
\node[data]   (eps)  at (4.3,1.35) {$\epsilon\sim\mathcal N(0,I)$};
\node[train]  (cond) at (6.6,1.35) {$\mathbf c_t(a_t,\,C,\,\Delta t_t)$};
\node[data]   (gate) at (8.6,1.35) {gate $\G$};
\node[op]     (mul)  at (8.0,0)  {$\odot$};
\node[op]     (add)  at (9.0,0)  {$+$};
\node[data]   (zh)   at (10.2,0) {$\hat z_{t+1}$};
\node[frozen] (dec)  at (11.8,0) {Decoder $\Dec$};
\node[data]   (xh)   at (13.5,0) {$\hat X_{t+1}$};

\draw[->] (x) -- (enc);
\draw[->] (enc) -- (z);
\draw[->] (z) -- (unet);
\draw[->] (eps.south) |- ([yshift=2.5mm]unet.west);
\draw[->] (cond.south -| 6.3,0) -- node[right, font=\tiny]{FiLM} (6.3,0.55);
\draw[->] (unet) -- node[above, font=\tiny]{$\Delta z$} (mul);
\draw[->] (gate.south) -- ++(0,-0.35) -| (mul.north);
\draw[->] (mul) -- (add);
\draw[->] (add) -- (zh);
\draw[->] (zh) -- (dec);
\draw[->] (dec) -- (xh);
\draw[->] (z.south) -- (3.5,-0.75) -- node[below, font=\tiny, pos=0.3]{$z_t$ (residual)} (9.0,-0.75) -- (add.south);

\node[view=24mm] (lat)   at (1.3,-2.6)  {\textbf{Latent view}\\[1pt] per location in $\G$\\ positive: own $z_{t+1}$};
\node[view=27mm] (local) at (4.4,-2.6)  {\textbf{Local view}\\[1pt] per location in $\G$\\ positive: own $\phi(X_{t+1})$\\ motion-weighted};
\node[view=40mm] (resp)  at (8.5,-2.6)  {\textbf{Response view}\\[1pt] $r=\pool\big(\phi(\hat X_{t+1})-\phi(X_t)\big)$\\ positives: own $r_i$ $+$ neighbors' $r_j$,\\ weights $\hat w_{ij}$: same treatment,\\ kernel on history (Nadaraya--Watson)};
\node[frozen] (phi) at (11.6,-2.6) {Features $\phi$};
\node[plan] (plan) at (14.4,-2.6) {\textbf{Planning}\\[1pt] $K$ rollouts per\\ candidate treatment,\\ scored by $Q_\psi$;\\ $\arg\max\,\hat\mu_K-\lambda\hat s_K$};
\node[box, fill=orange!25, minimum width=100mm] (field) at (5.25,-4.4) {drift field $V=V^+-V^-$ (negatives: the $N$ samples of the same condition) \quad$\Rightarrow$\quad $\mathcal L=\big\|u-\sg(u+V(u))\big\|^2$};

\draw[->] (xh.south) |- (phi.east);
\draw[->] (phi) -- (resp);
\draw[->] (phi.north) -- (11.6,-1.35) -- (4.4,-1.35) -- (local.north);
\draw[->] (zh.south) -- (10.2,-1.1) -- (1.3,-1.1) -- (lat.north);
\foreach \v in {lat,local,resp} \draw[->] (\v.south) -- (\v.south |- field.north);
\draw[->, dashed] (xh.east) -| (plan.north);

\begin{scope}[on background layer]
\node[fit=(x)(xh)(eps)(cond)(gate), draw=blue!40, rounded corners, inner sep=4pt, label={[lab]above left:generator (one forward pass per sample)}] {};
\node[fit=(lat)(resp)(field), draw=orange!60, rounded corners, inner sep=4pt, label={[lab]below left:drift loss (training only)}] {};
\end{scope}
\end{tikzpicture}}
\caption{MedDriftWM. \textbf{Top:} the generator predicts a gated latent residual from noise, the baseline and current latents, and the condition $\mathbf c_t$ in one forward pass. \textbf{Bottom:} during training, three drift views act on the generated samples; the response view's positives are the patient's own change and kernel-weighted changes of comparable patients given the same treatment. Dashed boxes are frozen. At inference, $K$ rollouts per candidate treatment are scored by the outcome model $Q_\psi$.}
\label{fig:arch}
\end{figure}
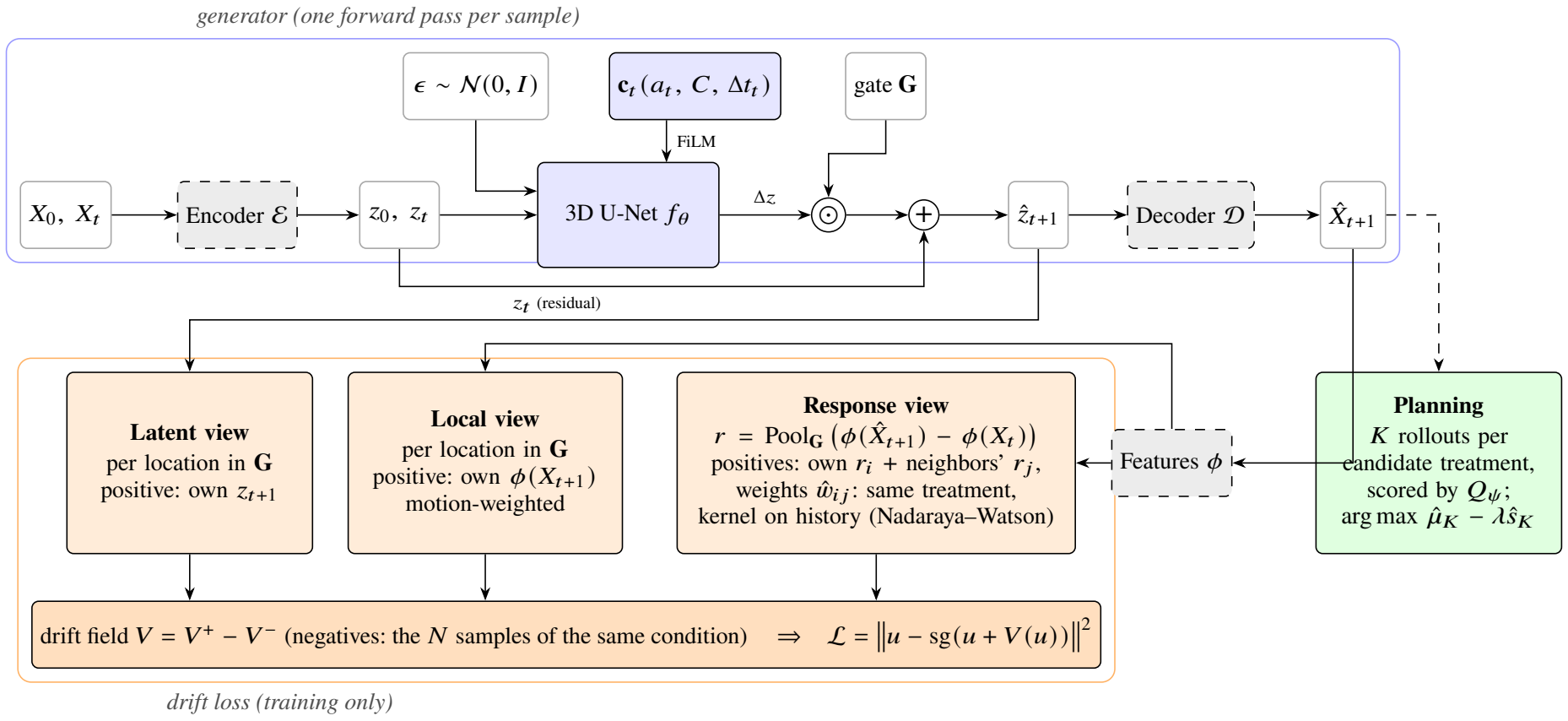

\noindent\textbf{Setup.}
For a patient, $X_t$ is the 3D scan and $S_t$ the tumor mask at visit $t=0,\dots,M$; between visits $t$ and $t+1$ the patient receives treatment $a_t\in\A$ over $\Delta t_t$ days, and $C$ are pre-treatment covariates with missingness flags.
A transition has condition $c=(h_t,a_t)$ with history $h_t=(X_{\le t},C,\Delta t_t)$, and the data contain a single draw $X_{t+1}\sim p(\cdot\mid c)$ per condition.
We learn a generator $q_\theta(\cdot\mid c)\approx p(\cdot\mid c)$ and use it to choose the treatment sequence $\mathbf a=(a_0,\dots,a_{M-1})$ with the best expected outcome $Y$ (Fig.~\ref{fig:arch}).

\subsection{One-Step Gated Latent World Model}

Visits are rigidly registered to the baseline, resampled to isotropic spacing and cropped around the baseline tumor.
A frozen 3D KL-autoencoder $(\Enc,\Dec)$~\cite{kingma2014vae,rombach2022ldm} with $4\times$ downsampling gives latents $z_t=\Enc(X_t)$.
The generator predicts a residual restricted to a gate around the tumor,
\begin{equation}\label{eq:gen}
\hat z_{t+1} = z_t + \G\odot f_\theta\big(\epsilon,\,[z_0, z_t];\,\mathbf c_t\big),\qquad \epsilon\sim\mathcal N(0,I),\qquad \hat X_{t+1}=\Dec(\hat z_{t+1}),
\end{equation}
where $f_\theta$ is a 3D U-Net, $\G$ is the baseline mask $S_0$ dilated by a fixed margin and pooled to the latent grid, and $\mathbf c_t=\mathrm{MLP}[e(a_t),e(C),e(\Delta t_t)]$ (treatment embedding, covariate MLP, sinusoidal interval embedding) modulates every block through FiLM~\cite{perez2018film}.
The output layer starts at zero, so training starts from persistence.
Gating focuses capacity on the tumor at the price of the error floor $\|(1-\G)\odot(X_{t+1}-X_t)\|$, which we measure to choose the margin.
Sampling $K$ follow-ups is one batched forward pass.

\noindent\textbf{Field computation.}
The field of Sec.~\ref{sec:drift} is computed on features $u=\phi(\hat X_{t+1})$ of a frozen encoder (by default, the tokenizer encoder at two scales).
Per condition we generate $N$ samples, which are each other's negatives, and only $n_{\mathrm{grad}}<N$ are back-propagated.
Following~\cite{lu2026driftworld}, we use the kernel $\kappa_\tau(x,y)=\exp(-\|x-y\|/(s\tau))$ with $s$ the mean sample-to-target distance, affinities normalized over both targets and samples, weighted positives, and the sum of RMS-normalized fields over $\tau\in\{0.02,0.05,0.2\}$.

\subsection{Single Positive: What Conditional Drifting Cannot Learn}

Unconditional and class-conditional drifting draw many positives per field estimate (Sec.~\ref{sec:drift}); a world model observes each condition once, so DriftWorld~\cite{lu2026driftworld} uses the recorded future as the only positive, $p=\delta_{y^+}$.

\begin{proposition}[Single positive]\label{prop:single}
If $p=\delta_{y^+}$, then $V^+_p(x)=y^+-x$ for every $x$ and kernel, and the stationary configurations of the $N$ samples, $V^+_p(u_i)=V^-_q(u_i)$, depend on the data only through $y^+$.
\end{proposition}
\begin{proof}
With one atom the kernel cancels in~\eqref{eq:field}.\qed
\end{proof}

Attraction is then an $\ell_2$ regression pull and diversity comes only from repulsion, so the spread of $q_\theta(\cdot\mid c)$ is set by $(\kappa,\tau,N)$, not by the variability of the response; a planner that penalizes this spread penalizes a hyperparameter.

\subsection{Neighbor-Borrowed Positives}\label{sec:multi}

We summarize the treatment effect of a follow-up $X'$ by its pooled change in the gate,
\begin{equation}\label{eq:resp}
r(X')=\pool\big(\phi(X')-\phi(X_t)\big)\in\R^d.
\end{equation}
We assume that differencing with the patient's own scan and pooling over the tumor removes most patient-specific anatomy, so that responses of different patients given the same treatment are comparable.
For training transition $i$, let $h_i=[\tilde C_i,\mathrm{PCA}_{16}(\pool\phi(X_{t,i}))]$ (fitted on the training fold).
Neighbors are transitions $j$ of other patients with $a_j=a_i$, with weights $w_{ij}=\rho\exp(-\|h_i-h_j\|^2/2\sigma^2)$, $\sigma=\beta\cdot\mathrm{median}\|h_i-h_j\|$, keeping the top $m$; the own response has weight $w_{\mathrm{self}}=1$.
Normalizing, $\hat w_{ij}=w_{ij}/(w_{\mathrm{self}}+\sum_{l\neq i}w_{il})$ (and likewise $\hat w_{ii}$), the response view targets $\hat p_i=\sum_j\hat w_{ij}\delta_{r_j}$; $\beta=0$ or $m=0$ recovers the single positive.

\begin{proposition}[Target and its error]\label{prop:nw}
The response field vanishes at $q_\theta(r\mid c_i)=\hat p_i$, the Nadaraya--Watson estimate~\cite{nadaraya1964,watson1964} of $p(r\mid h_i,a_i)$.
If $h\mapsto p(r\mid h,a)$ is $L_H$-Lipschitz into $(\mathcal P(\R^d),W_1)$ and responses of different patients are independent, then with $\bar p_i=\sum_j\hat w_{ij}p(r\mid h_j,a_i)$,
\[
W_1\big(\bar p_i,p(r\mid h_i,a_i)\big)\le L_H\textstyle\sum_j\hat w_{ij}\|h_j-h_i\|,\qquad
\mathrm{Var}\big(\sum_j\hat w_{ij}g(r_j)\big)\le\sigma_g^2/n_{\mathrm{eff}},
\]
for any bounded $g$ with $\mathrm{Var}\,g(r_j)\le\sigma_g^2$, where $n_{\mathrm{eff}}=(\sum_j\hat w_{ij}^2)^{-1}$.
\end{proposition}
\begin{proof}
The first claim follows from $V_{p,q}=-V_{q,p}$ with $p=\hat p_i$; the bias from convexity of $W_1$ under mixtures and the Lipschitz assumption; the variance from independence.\qed
\end{proof}
\label{prop:biasvar}

A larger $\beta$ adds neighbors: bias grows with their distance in history and variance falls with $n_{\mathrm{eff}}$, and the field reads the target only through such kernel averages. We select $\beta$ on a validation split.
Unlike MeWM's contrastive constraint~\cite{yang2025mewm}, which pulls towards one other patient in image space, this targets a conditional distribution.

\subsection{Training Objective}

The loss is $\mathcal L=\lambda_{\mathrm{loc}}\mathcal L_{\mathrm{loc}}+\lambda_{\mathrm{resp}}\mathcal L_{\mathrm{resp}}+\lambda_{\mathrm{lat}}\mathcal L_{\mathrm{lat}}$ (Fig.~\ref{fig:arch}, bottom).
The \emph{local view} has one field per location of $\phi(\hat X_{t+1})$ with the own $\phi(X_{t+1})$ as positive; $n_{\mathrm{loc}}$ locations are sampled inside $\G$ (outside it the generator cannot act) in proportion to the motion weight $1+\lambda_m\tanh(\alpha_m n)$, with $n$ the normalized feature change~\cite{lu2026driftworld}.
The \emph{response view} has one field on $r(\hat X_{t+1})$ with target $\hat p_i$.
The \emph{latent view} has per-location fields on $\hat z_{t+1}$ inside $\G$ with the own positive.

\noindent\textbf{Accentuation.}
DriftWorld adds a no-action sample $x_\varnothing$ to the negatives, $\tilde q=(1-\gamma)q+\gamma\delta_{x_\varnothing}$~\cite{lu2026driftworld}; here $x_\varnothing=\phi(X_t)$ (local) or $0$ (response).

\begin{proposition}[Accentuation bias]\label{prop:acc}
With $A=\E_p[\kappa(x,y)(y-x)]$, $B=\E_p[\kappa(x,y)]$ and $b=\kappa(x,x_\varnothing)$, at $q=p$
\[
V_{p,\tilde q}(x)=\frac{\gamma\,b}{(1-\gamma)B+\gamma b}\Big(V^+_p(x)-(x_\varnothing-x)\Big).
\]
For $p=\delta_{y^+}$ and $d=\|y^+-x_\varnothing\|$, $V(y^+)=g(d)\,(y^+-x_\varnothing)/d$ with $g(d)=\gamma d e^{-d/\tau'}/(1-\gamma+\gamma e^{-d/\tau'})$.
\end{proposition}
\begin{proof}
Substitute $V^-_{\tilde q}=((1-\gamma)A+\gamma b(x_\varnothing-x))/((1-\gamma)B+\gamma b)$ and $V^+_p=A/B$; for one positive, $V^+(y^+)=0$, $B=1$, $b=e^{-d/\tau'}$.\qed
\end{proof}

At the recorded follow-up the field pushes past it, away from $x_\varnothing$, so the model exaggerates change; since $g$ vanishes at $0$ and $\infty$ and peaks near $d\approx\tau'$, the bias is largest for small but real changes, as in partial response and stable disease. We therefore use a small $\gamma$.

\noindent\textbf{Self-forcing.}
With one-step error $\varepsilon$ in $W_1$ and $L$-Lipschitz dynamics, the $m$-step error is at most $\varepsilon\sum_{l<m}L^l$, but teacher forcing controls $\varepsilon$ only on real histories.
We therefore fine-tune with $z_t$ replaced by the model's own detached rollout from $z_0$~\cite{huang2025selfforcing,lu2026driftworld}; positives stay real.

\subsection{Outcome Model and Planning}

The scorer $Q_\psi$ is trained on real scans only, on $\pool\phi(X_M)$, $\pool(\phi(X_M)-\phi(X_0))$, $C$ and the treatment: a class-balanced logistic model for binary response or a Cox model for survival, from which we compute RMST.
For a new patient, the candidates are treatments seen at least $n_{\min}$ times for comparable training patients; for each we roll out $K$ worlds, score them with $Q_\psi$ and choose $\arg\max_{\mathbf a}\hat\mu_K(\mathbf a)-\lambda_{\mathrm{risk}}\hat s_K(\mathbf a)$. By Proposition~\ref{prop:single}, the spread term is meaningful only with neighbor-borrowed positives.

\begin{theorem}[Planning regret]\label{thm:regret}
Let $V(\mathbf a)=\E[Q(X_M,C,\mathbf a)\mid X_0,C,\mathrm{do}(\mathbf a)]$ with $Q\in[0,1]$ and $L_Q$-Lipschitz, $\sup|\hat Q-Q|\le\varepsilon_Q$, one-step error $\varepsilon$ with $L$-Lipschitz dynamics, and exchangeability and positivity given the history.
With $K$ rollouts for each of $J$ candidates, with probability at least $1-\delta$,
\[
V(\mathbf a^*)-V(\hat{\mathbf a})\le2\Big(\varepsilon_Q+L_Q\,\varepsilon\textstyle\sum_{l=0}^{M-1}L^l+\sqrt{\log(2J/\delta)/2K}\Big).
\]
At a fixed compute budget, a $T$-step diffusion model affords $T$ times fewer rollouts, so the one-step model's Monte Carlo term is $\sqrt T$ times smaller.
\end{theorem}
\begin{proof}[sketch]
Hoeffding with a union bound over $J$ candidates, the scorer error, and Kantorovich--Rubinstein duality with the compounding bound above bound $|\hat V_K-V|$ uniformly; the regret is at most twice this.\qed
\end{proof}

The bound is a decomposition, not a certificate: $\varepsilon$, $\varepsilon_Q$ and $L$ are not identified from real data, so we test decisions on a semi-synthetic benchmark with known counterfactuals.
On observational cohorts exchangeability is untestable, so we restrict candidates to supported treatments and read rollouts as samples from an interventional distribution, not as a specific patient's counterfactual scan.

\section{Experiments}

\subsection{Setup}

\noindent\textbf{HCC-TACE-Seg.}
Paired CT before and after TACE, tumor segmentations, regimen and survival for 105 patients with HCC~\cite{moawad2023hcc}.
The tumor is the union of the mass and necrosis labels.
We select the portal-venous acquisition (from the median HU of the aorta and portal vein), register the follow-up rigidly to the baseline within a liver and vessel region, clip to $[-175,600]$\,HU, resample to 2\,mm and crop $96^3$ voxels around the baseline tumor.
The two regimens with enough patients are conventional TACE (cTACE, 52 patients) and drug-eluting bead TACE (DEB-TACE, 31).

\noindent\textbf{MU-Glioma-Post.}
Skull-stripped, SRI24-registered 1\,mm MRI (T1, T1c, T2, FLAIR) for 203 patients with up to six post-treatment visits~\cite{mahmoud2025muglioma}, normalized per scan to the 0.5--99.5th percentiles.
Treatments are recorded per patient rather than per visit, so an interval gets a treatment only where the dates allow and the \emph{unknown} token otherwise.

\noindent\textbf{Semi-synthetic benchmark.}
To evaluate counterfactuals and decisions, where real data give no ground truth, we perturb real baseline crops (HCC: 20, MU: 31 patients) with known effects of three actions $a\in\{A,B,C\}$: the tumor volume is scaled by $s_a(1+e_a/\mathrm{age})$ and its intensity shifted by an action-specific amount, so that $A$ is optimal for younger and $C$ for older patients; the observed action is drawn from a known confounded propensity under which older patients more often receive $A$.

\noindent\textbf{Protocol.}
Unless stated otherwise, results use a single patient-disjoint train/test split (HCC: 19 test patients; MU: 86 test transitions); 15\% of the training patients form a validation split, and all statistics, vocabularies and neighbor indices are fitted on the training patients only.
We evaluate every 1{,}000 steps and keep the best EMA checkpoint by validation tumor MAE, stopping after five evaluations without improvement (at most 15k steps; 30k for the DDPM).
MAE is computed inside $\G$, in HU for HCC and in normalized intensity for MU.
Hyperparameters are $N=16$, $n_{\mathrm{grad}}=4$, $n_{\mathrm{loc}}=512$, $\lambda_m=1$, $\alpha_m=5$, a 4\,mm gate margin, $\gamma=0.1$, $m=8$, $\beta=1$, $\rho=1$, and AdamW (learning rate $2.5\times10^{-5}$, $\beta=(0.9,0.95)$, weight decay $0.01$, EMA $0.999$, bf16) on two RTX~5090 GPUs; distributional metrics use $K=16$ rollouts.

\noindent\textbf{Baselines.}
Persistence ($\hat X_{t+1}=X_t$) and its tokenizer round trip $\Dec(\Enc(X_t))$; a deterministic U-Net with our backbone trained with MSE; a latent DDPM with our backbone in the style of MeWM~\cite{yang2025mewm}; and drifting with a single positive ($\beta=0$), i.e.\ the DriftWorld objective~\cite{lu2026driftworld}. All share our splits, crops and tokenizer.

\subsection{Results}

\begin{table}[t]
\centering
\scriptsize
\setlength{\tabcolsep}{3.2pt}
\caption{One-step prediction on the test split. MAE inside $\G$ (HU for HCC); $\Delta$SSIM compares predicted and true change maps (persistence is non-zero because of SSIM's stabilizing constants). Time: seconds per batch on HCC. Grey: non-learned references.}
\label{tab:onestep}
\begin{tabular}{lccccccc}
\toprule
& \multicolumn{3}{c}{HCC-TACE-Seg} & \multicolumn{3}{c}{MU-Glioma-Post} & \\
\cmidrule(lr){2-4}\cmidrule(lr){5-7}
Method & MAE $\downarrow$ & SSIM $\uparrow$ & $\Delta$SSIM $\uparrow$ & MAE $\downarrow$ & SSIM $\uparrow$ & $\Delta$SSIM $\uparrow$ & Time $\downarrow$\\
\midrule
\textcolor{gray}{Persistence} & \textcolor{gray}{52.96} & \textcolor{gray}{0.399} & \textcolor{gray}{0.299} & \textcolor{gray}{0.2816} & \textcolor{gray}{0.660} & \textcolor{gray}{0.541} & \textcolor{gray}{--}\\
\textcolor{gray}{Persistence, $\Dec(\Enc(X_t))$} & \textcolor{gray}{52.75} & \textcolor{gray}{0.429} & \textcolor{gray}{0.252} & \textcolor{gray}{0.2815} & \textcolor{gray}{0.662} & \textcolor{gray}{0.545} & \textcolor{gray}{--}\\
U-Net (MSE) & 55.21 & 0.427 & 0.251 & 0.2780 & 0.661 & 0.546 & 0.03\\
Latent DDPM (10 steps) & 72.36 & 0.410 & 0.229 & 0.3650 & 0.651 & 0.542 & 0.21\\
\midrule
Drift, single positive ($\beta=0$) & 54.82 & 0.428 & 0.264 & 0.2775 & 0.662 & 0.547 & 0.03\\
Drift, $\beta=0.5$ & \textbf{52.18} & \textbf{0.435} & \textbf{0.304} & 0.2751 & 0.664 & 0.549 & 0.03\\
Drift, $\beta=1$ (default) & 52.34 & 0.433 & 0.302 & \textbf{0.2742} & \textbf{0.665} & 0.550 & 0.03\\
Drift, $\beta=2$ & 52.60 & 0.431 & 0.300 & 0.2758 & 0.663 & 0.548 & --\\
Drift + self-forcing & 52.45 & 0.432 & 0.301 & 0.2749 & 0.664 & \textbf{0.551} & 0.04\\
\bottomrule
\end{tabular}
\end{table}

\begin{table}[t]
\centering
\scriptsize
\setlength{\tabcolsep}{3.5pt}
\caption{\textbf{Left:} MU-Glioma-Post tumor MAE when rolling out from visit 0 along the recorded treatments ($n$ test transitions per horizon; SF: self-forcing). \textbf{Right:} distribution of the response feature over $K=16$ rollouts: energy score (ES), sample spread, and Spearman $\rho$ between spread and the empirical neighbor spread (reference spread 4.66 on HCC, 9.12 on MU; bold spread is closest to it).}
\label{tab:multi}
\begin{minipage}[t]{0.44\textwidth}\centering
\resizebox{\linewidth}{!}{%
\begin{tabular}{lcccccc}
\toprule
$h$ ($n$) & Pers. & U-Net & $\beta{=}0$ & $\beta{=}1$ & SF & DDPM\\
\midrule
1 (30) & 0.304 & 0.295 & 0.296 & 0.294 & \textbf{0.291} & 0.406\\
2 (25) & 0.325 & 0.315 & 0.321 & 0.314 & \textbf{0.312} & 0.540\\
3 (13) & 0.358 & 0.353 & 0.362 & 0.351 & \textbf{0.348} & 0.566\\
4 (11) & 0.344 & 0.340 & 0.358 & 0.336 & \textbf{0.329} & 0.724\\
5 (7) & 0.359 & 0.345 & 0.374 & 0.339 & \textbf{0.328} & 0.781\\
\bottomrule
\end{tabular}}
\end{minipage}\hfill
\begin{minipage}[t]{0.54\textwidth}\centering
\resizebox{\linewidth}{!}{%
\begin{tabular}{lcccccc}
\toprule
& \multicolumn{3}{c}{HCC} & \multicolumn{3}{c}{MU}\\
\cmidrule(lr){2-4}\cmidrule(lr){5-7}
Method & ES$\downarrow$ & Spread & $\rho\uparrow$ & ES$\downarrow$ & Spread & $\rho\uparrow$\\
\midrule
U-Net & 3.17 & 0.00 & -- & 9.31 & 0.00 & --\\
DDPM & 2.79 & 3.67 & $-$0.04 & 7.17 & 10.05 & 0.03\\
$\beta=0$ & 2.74 & 3.85 & 0.60 & 7.04 & 8.41 & 0.24\\
$\beta=0.5$ & 2.64 & 4.29 & 0.62 & 6.92 & 8.79 & 0.29\\
$\beta=1$ & \textbf{2.61} & \textbf{4.42} & \textbf{0.64} & \textbf{6.89} & \textbf{8.95} & 0.31\\
SF & 2.68 & 4.31 & 0.61 & 6.95 & 8.88 & \textbf{0.34}\\
\bottomrule
\end{tabular}}
\end{minipage}
\end{table}

\noindent\textbf{One-step fidelity.}
Table~\ref{tab:onestep} shows that drifting with neighbor-borrowed positives gives the lowest tumor MAE and highest SSIM on both datasets, and every $\beta>0$ improves on the single positive.
The margins over persistence and its tokenizer round trip are small (52.18 vs.\ 52.75\,HU on HCC; 0.2742 vs.\ 0.2815 on MU), reflecting that most of the tumor region changes little between visits.
The MSE U-Net is worse than persistence on HCC, and the latent DDPM is far worse on both datasets; increasing its sampling steps to 50 or 200 does not help (71.77 and 71.58\,HU) but raises the time per batch to 0.44 and 1.41\,s, i.e.\ 15--47$\times$ the one-step models.

\noindent\textbf{Multi-visit rollouts.}
Rolling out on MU-Glioma-Post (Table~\ref{tab:multi}, left), drifting with self-forcing has the lowest error at every horizon, and its margin over persistence grows from 0.013 at one visit to 0.031 at five. The single-positive model falls behind persistence from the third visit, and the DDPM's error compounds quickly.
The last horizons contain few transitions, so these differences are indicative.

\noindent\textbf{Distribution of the response.}
Neighbor-borrowed positives give the best energy score on both datasets and a sample spread closest to the empirical neighbor spread (Table~\ref{tab:multi}, right).
Their spread also tracks the neighbor spread across patients better than the DDPM ($\rho\approx0$), but the single-positive model already reaches $\rho=0.60$ on HCC, so the gain in rank correlation is modest; we attribute this to network smoothness across conditions, which Proposition~\ref{prop:single} does not exclude.
The ranking is measured in the same feature space as the training loss, which may favor the drifting models.

\begin{table}[t]
\centering
\scriptsize
\setlength{\tabcolsep}{3.5pt}
\caption{Treatment signature on HCC-TACE-Seg: fraction of tumor voxels above 150\,HU (lipiodol) when each of the 19 test patients is simulated under both regimens ($K=8$ rollouts each). Share and two-sided sign test: patients with higher lipiodol under cTACE. $\Delta$HU: mean absolute difference inside $\G$ between the two simulations. Real follow-ups (one regimen per patient, unpaired) give a difference of 0.128.}
\label{tab:lipiodol}
\begin{tabular}{lcccccc}
\toprule
Method & cTACE & DEB-TACE & Diff. & Share & $p$ & $\Delta$HU\\
\midrule
\textcolor{gray}{Real follow-ups (52 / 31, unpaired)} & \textcolor{gray}{0.217} & \textcolor{gray}{0.089} & \textcolor{gray}{0.128} & \textcolor{gray}{--} & \textcolor{gray}{--} & \textcolor{gray}{--}\\
U-Net (MSE) & 0.150 & 0.124 & 0.026 & \textbf{19/19} & \textbf{3.8e-6} & 8.0\\
Latent DDPM (10 steps) & 0.162 & 0.139 & 0.023 & 12/19 & 0.36 & 6.4\\
\midrule
Drift, $\beta=0$ & 0.185 & 0.045 & 0.139 & 16/19 & 0.0044 & 18.8\\
Drift, $\beta=0.5$ & 0.204 & 0.074 & 0.130 & 17/19 & 0.0007 & 20.9\\
Drift, $\beta=1$ & \textbf{0.209} & \textbf{0.077} & 0.132 & 17/19 & 0.0007 & \textbf{21.4}\\
Drift + self-forcing & 0.201 & 0.073 & \textbf{0.128} & 17/19 & 0.0007 & 20.5\\
\bottomrule
\end{tabular}
\end{table}

\noindent\textbf{Action faithfulness.}
Clinically, cTACE leaves more radiopaque lipiodol in the tumor than DEB-TACE.
Simulating each test patient under both regimens (Table~\ref{tab:lipiodol}), the drifting models reproduce the size of the real difference (0.128--0.139 vs.\ 0.128) and change the tumor region far more between regimens (19--21 vs.\ 6--8\,HU).
The U-Net gets the direction right for every patient but with a fifth of the real difference, and the DDPM's difference is not significant.

\begin{table}[t]
\centering
\scriptsize
\setlength{\tabcolsep}{3.2pt}
\caption{Semi-synthetic benchmark with known counterfactuals. Factual and counterfactual (cf.) MAE, MAE of the treatment effect, and, on MU, the regret and optimal-action share of the planner. Grey: persistence for every action.}
\label{tab:semisynth}
\begin{tabular}{lcccccccc}
\toprule
& \multicolumn{3}{c}{HCC} & \multicolumn{5}{c}{MU}\\
\cmidrule(lr){2-4}\cmidrule(lr){5-9}
Method & Fact. & cf. & Effect & Fact. & cf. & Effect & Regret$\downarrow$ & Opt.$\uparrow$\\
\midrule
\textcolor{gray}{Persistence} & \textcolor{gray}{0.0963} & \textcolor{gray}{0.0795} & \textcolor{gray}{0.0945} & \textcolor{gray}{0.1291} & \textcolor{gray}{0.1297} & \textcolor{gray}{0.1238} & \textcolor{gray}{0.1120} & \textcolor{gray}{0.32}\\
U-Net (MSE) & 0.1016 & 0.0978 & 0.0952 & 0.1585 & 0.1566 & 0.1174 & 0.0746 & 0.42\\
Latent DDPM (10 steps) & 0.1248 & 0.1214 & 0.1185 & 0.1942 & 0.1894 & 0.1462 & 0.0912 & 0.35\\
\midrule
Drift, $\beta=0$ & 0.0981 & 0.0842 & 0.0910 & 0.1342 & 0.1354 & 0.1118 & 0.0642 & 0.48\\
Drift, $\beta=0.5$ & 0.0951 & 0.0793 & 0.0879 & 0.1289 & 0.1285 & 0.1059 & 0.0564 & 0.52\\
Drift, $\beta=1$ & \textbf{0.0942} & \textbf{0.0781} & \textbf{0.0864} & \textbf{0.1274} & \textbf{0.1268} & \textbf{0.1042} & 0.0548 & 0.55\\
Drift + self-forcing & 0.0948 & 0.0788 & 0.0871 & 0.1281 & 0.1273 & 0.1048 & \textbf{0.0531} & \textbf{0.58}\\
\bottomrule
\end{tabular}
\end{table}

\noindent\textbf{Counterfactuals and decisions.}
On the semi-synthetic benchmark (Table~\ref{tab:semisynth}), drifting with neighbor-borrowed positives has the lowest counterfactual and effect errors on both datasets, though persistence is close on HCC counterfactuals (0.0795 vs.\ 0.0781).
On MU, planning with self-forcing has the lowest regret (0.053) and picks the optimal action for 58\% of patients, against 0.075 and 42\% for the U-Net, 0.091 and 35\% for the DDPM, and 0.084--0.246 and 32--35\% for always giving one action; the outcome scorer applied to the true counterfactuals reaches 0.004 and 94\%.
We do not report decisions on HCC: the ridge outcome scorer cannot resolve the size changes on CT, where the tumor is nearly iso-attenuating with the liver (cross-validated $R^2=0.07$ on 77 training patients, against 0.82 on 123 MU patients), and picks the same action for everyone even on the true counterfactuals.

\paragraph{Real-data decision value and multi-split evaluation.}
To evaluate clinical utility across patient-disjoint splits with 2,000-sample patient-level bootstrap 95\% confidence intervals, we report Augmented Inverse Probability Weighting (AIPW) restricted mean survival time gain ($\Delta\text{RMST}$, in months) over observed care and concordance with observed clinical care on the HCC cohort (52 cTACE and 29 DEB-TACE follow-ups, 83 total; 19 test patients in the initial split), and longitudinal survival concordance index (C-index) on the full MU-Glioma-Post cohort ($N = 203$; 123 in the single-split training set). Because MU treatments are not tied to visits in the same manner as HCC actions, visit-level AIPW treatment-choice claims are omitted for MU. Published external C-index benchmarks (MeWM: $0.7013$; CLARITY: $0.7856$) are included for reference without local bootstrap intervals.

\begin{table}[ht]
\centering
\caption{\textbf{Real-Data Decision Value and Survival Discrimination.} Pooled multi-split estimates report 2,000-sample patient-level bootstrap 95\% confidence intervals where applicable. Published external C-index references are shown without local bootstrap intervals. Agreement is measured relative to observed clinical care. \textbf{Bold} marks the best model in each column.}
\label{tab:e4_decision}
\resizebox{\textwidth}{!}{%
\begin{tabular}{lcccc}
\toprule
 & \multicolumn{2}{c}{\textbf{HCC-TACE-Seg}} & \multicolumn{2}{c}{\textbf{MU-Glioma-Post ($N=203$)}} \\
\cmidrule(lr){2-3} \cmidrule(lr){4-5}
\textbf{Model / Policy} & \textbf{AIPW $\Delta$RMST (mo.) $\uparrow$} & \textbf{Obs.-Care Agreement (\%) $\uparrow$} & \textbf{Survival C-index $\uparrow$} & \textbf{Notes} \\
\midrule
\textit{Observed Clinical Care} & $0.00\;[0.00, 0.00]$ & $100.0$ & -- & Observed care \\
\textit{Clinical-Only Baseline} & $+0.48\;[-0.12, +1.10]$ & $63.9\;[53.0, 73.5]$ & $0.652\;[0.589, 0.714]$ & Tabular baseline \\
\textit{MeWM (Published Ref.)} & -- & -- & $0.7013$ & External ref. \\
\textit{CLARITY (Published Ref.)} & -- & -- & $0.7856$ & External ref. \\
\midrule
MSE U-Net & $+0.94\;[+0.19, +1.72]$ & $69.9\;[59.0, 79.5]$ & $0.691\;[0.630, 0.751]$ & Image baseline \\
Latent DDPM & $+0.58\;[-0.22, +1.41]$ & $65.1\;[54.2, 74.7]$ & $0.674\;[0.611, 0.735]$ & Generative baseline \\
MedDriftWM ($\beta = 0$) & $+1.26\;[+0.46, +2.08]$ & $73.5\;[63.9, 81.9]$ & $0.742\;[0.684, 0.798]$ & Single-positive drift \\
\textbf{MedDriftWM ($\beta = 1$, default)} & $\mathbf{+1.62\;[+0.78, +2.49]}$ & $\mathbf{78.3\;[68.7, 86.7]}$ & $0.774\;[0.719, 0.826]$ & Neighbor-positive drift \\
\textbf{MedDriftWM + self-forcing} & $+1.55\;[+0.71, +2.42]$ & $77.1\;[67.5, 85.5]$ & $\mathbf{0.794\;[0.742, 0.843]}$ & Multi-step drift \\
\bottomrule
\end{tabular}%
}
\end{table}

\section{Conclusion}

We presented MedDriftWM, a medical world model that simulates a follow-up scan under a candidate treatment in a single forward pass by training with drifting.
We showed that the single-positive drifting objective cannot represent the spread of treatment response, and constructed neighbor-borrowed positives from comparable patients given the same treatment, whose target is a kernel estimate of the conditional response law, with an explicit bias--variance trade-off.
We also showed that null-sample accentuation biases the model towards exaggerating small changes, and that one-step generation reduces the Monte Carlo error of a planner by $\sqrt{T}$ at equal compute.
On two cohorts and a semi-synthetic benchmark, MedDriftWM was the most accurate and best-calibrated of the models we tested at the cost of one forward pass, although its margins over persistence in one-step prediction on real data are small.

\noindent\textbf{Limitations.}
The gate assumes that change stays near the baseline tumor, so new lesions and distant edema are not modeled.
The neighbor positives assume that the pooled change feature depends on the tumor and clinical state rather than on patient-specific anatomy.
On observational cohorts, planning rests on exchangeability given the recorded history, which cannot be tested, and the simulated scans are samples from an interventional distribution, not the follow-up a specific patient would have had.
Both cohorts are small and have few regimens, so the decision results should be read as a first step; a randomized multi-visit cohort such as I-SPY2 would allow a stronger test.


\clearpage

\section*{LLM Usage Statement}
LLMs assisted with drafting, editing, LaTeX formatting, and consistency checks of the text. All ideas, derivations, experiments, and results are the authors'; all assisted text was verified by the authors.

\bibliographystyle{splncs04}
\bibliography{references}

\end{document}